\documentclass{IEEEoj}
\usepackage{cite}
\usepackage{amsmath,amssymb,amsfonts}
\usepackage{graphicx,color}
\usepackage{textcomp}
\usepackage{hyperref}

\usepackage{multirow}
\usepackage{colortbl}
\usepackage{amsfonts} 
\usepackage{amssymb}
\usepackage{gensymb}

\usepackage[dvipsnames]{xcolor}
\usepackage{array}
\usepackage{makecell}
\usepackage{mathtools}
\usepackage{dsfont}
\usepackage{tikz}
\usetikzlibrary{arrows.meta, positioning, shapes.geometric}
\usetikzlibrary{calc}
\usepackage{booktabs}
\usepackage{pgfplots}
\pgfplotsset{compat=1.18}
\usepgfplotslibrary{groupplots}
\usepackage{tabularx} 
\usepackage{ragged2e} 

\makeatletter
\newcommand{\thickhline}{%
    \noalign {\ifnum 0=`}\fi \hrule height 1pt
    \futurelet \reserved@a \@xhline}

\usepackage{siunitx}
\DeclareSIUnit\MWh{MWh}
\DeclareSIUnit\MMBtu{MMBtu}

\let\labelindent\relax
\usepackage{enumitem}

\usepackage{float}      
\usepackage{algorithm}  
\usepackage{algpseudocode} 
\algrenewcommand\algorithmicrequire{\textbf{Input:}}
\algrenewcommand\algorithmicensure{\textbf{Output:}}

\makeatletter
\newcommand\fs@norules{\def\@fs@cfont{\bfseries}\let\@fs@capt\floatc@ruled
  \def\@fs@pre{}%
  \def\@fs@post{}%
  \def\@fs@mid{\kern3pt}%
  \let\@fs@iftopcapt\iftrue}
\makeatother
\floatstyle{norules}
\restylefloat{algorithm}
\algtext*{EndIf}
\algtext*{EndFor}

\def\BibTeX{{\rm B\kern-.05em{\sc i\kern-.025em b}\kern-.08em
    T\kern-.1667em\lower.7ex\hbox{E}\kern-.125emX}}
\AtBeginDocument{\definecolor{green}{cmyk}{1,0,1,0.5}}
\def\OJlogo{\vspace{-14pt}\includegraphics[height=28pt]{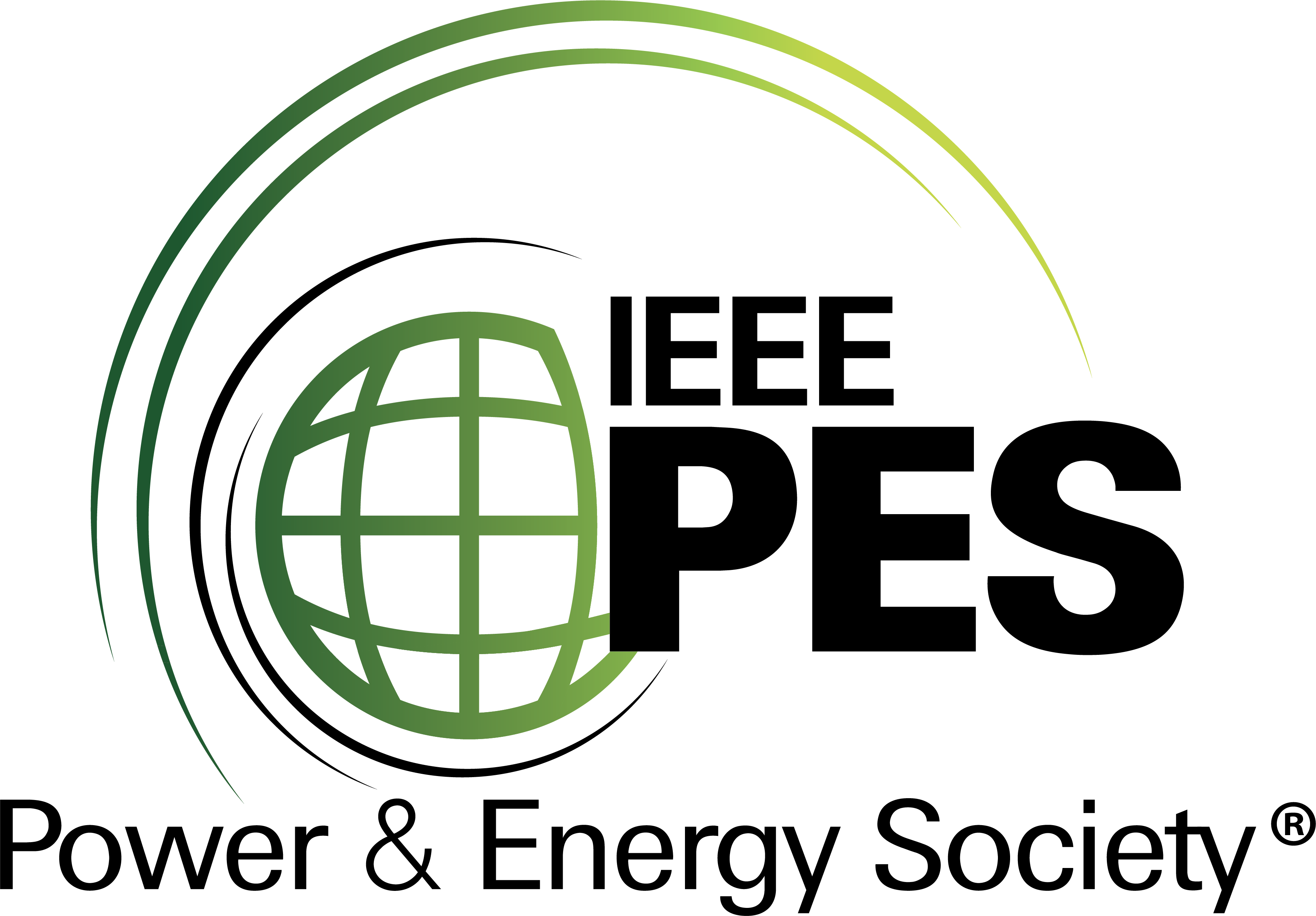}}

\makeatletter
\AtBeginDocument{\def\OJlogo{}}
\makeatother
\begin{document}

\title{Machine Learning-Based Day-Ahead Renewable Curtailment Forecasting}

\author{Michael~Galsim$^1$
, Keyi~Wang$^1$,
Robert~Mieth$^1$,
Ahmed~Aziz~Ezzat$^1$\authorrefmark{1}}
\affil{Department of Industrial \& Systems Engineering, Rutgers University, NJ, 08854, USA.}
\corresp{*CORRESPONDING AUTHOR: Ahmed~Aziz~Ezzat (contact e-mail: aziz.ezzat@rutgers.edu).}
\markboth{Day-Ahead Renewable Curtailment Forecasting}{Galsim \textit{et al.}}

\begin{abstract}
The growing integration of renewable energy resources into power
systems has led to more frequent occurrences of renewable generation curtailment. 
Accurate, day-ahead curtailment forecasts can support operational planning and market decisions, but their usefulness depends on being generated {prior to} market closure, using only information available at forecast issuance. This study investigates the extent to which machine learning methods can directly forecast day-ahead renewable generation curtailment events using publicly accessible power-system, market, calendar and weather information, with application to the California Independent System Operator (CAISO).
We formulate the curtailment forecasting task as a rolling-window classification problem, defining a curtailment event as hourly curtailed generation exceeding a prespecified fraction of total scheduled generation. Prior to market closure (10:00 a.m. on the day before delivery for CAISO), 24 hourly curtailment predictions are generated for the following day (00:00–23:00) using only information available at forecast issuance. Statistical, ensemble, and deep learning classifiers are trained on publicly accessible generation, load, price, weather, and calendar data from CAISO. A full year of out-of-sample testing shows that tree-and ensemble-based models achieve accuracy above 90\%, outperforming threshold-based policies that compare system load and generation levels. 

\end{abstract}

\begin{IEEEkeywords}
curtailment, forecasting, machine learning, power systems, renewable energy. \vspace{-1cm}
\end{IEEEkeywords}


\maketitle
\section{Introduction}
Electric power systems worldwide are scaling variable renewable energy (VRE) resources to unprecedented levels as part of the transition toward more sustainable energy systems. In 2025, VREs, mainly wind and solar, accounted for approximately 17\% of global electricity generation, with projections to reach 28\% by 2031 \cite{IEA2026Renewables}.

In parallel, this rapid growth in VRE penetration has been accompanied by a significant increase in renewable energy curtailment, which 
occurs primarily when available wind and solar generation cannot be accommodated by the power system  either for 
operational or economic reasons. Operational curtailment typically arises when output exceeds local demand and the surplus cannot be exported because of limited transmission capacity or voltage-driven injection limits. Under such conditions, renewable energy becomes effectively ``trapped'' in regions with limited ability to deliver power to load centers. 
Curtailment can also be economically motivated, 
where economic system dispatch may favor the curtailment of VRE resources to avoid additional system costs, such as the cycling and redispatch of inflexible thermal units, giving rise to the so-called ``economic curtailment'' \cite{nrel2014curtailment}.

Looking ahead, curtailment is expected to become an increasingly routine feature of power systems as VRE deployment continues to outpace transmission upgrades, storage expansion, and flexible demand practices \cite{IEA2026Renewables}. 
In Texas, for example, 
projections suggest that the curtailment of wind and solar resources could reach up to 13\% and 19\%  of available generation, respectively, by 2035  
\cite{eia2023forecast}. 
In China, recent reports project solar curtailment to surpass 5\% in 21 provinces over the next decade, signaling persistent localized constraints despite continued network expansion  \cite{reuters2025forecast}. 
Similar projections of increasing curtailment have been reported across several other electricity systems worldwide \cite{wood2025forecast}. 

Despite these trends, accurately forecasting renewable energy curtailment remains challenging because it results from the complex interaction of multiple factors, including weather conditions, renewable generation, electricity demand, transmission constraints, and market prices. Moreover, these drivers are themselves uncertain and evolve across spatial and temporal scales, making curtailment difficult to anticipate using any single source of information \cite{golden2015curtailment,acun2024curtailment, maji2025curtailment}. 

Traditionally, modeling VRE curtailment relies on detailed power system simulations that model generation and transmission constraints to estimate the amount of renewable energy that cannot be accommodated by the grid \cite{waite2016modeling, wiest2016dynamic, li2020stochastic, wang2023ac}. These require detailed system-level inputs and the solution of computationally intensive optimization or simulation models. 
This motivates complementary data-driven approaches that predict curtailment directly from historical data, without requiring expensive simulations at prediction time.

There is a small but growing body of work exploring data-driven approaches to curtailment prediction, using both operator-specific datasets and publicly accessible system-level information. In distribution-grid settings, Memmel \textit{et al.} \cite{memmel2021curtailment, memmel2023curtailment} develop neural network-based approaches that leverage operator telemetry, including transformer loading and other grid measurements, to predict congestion-related renewable curtailment while accounting for power-flow conditions and uncertainty. Shams \textit{et al.} \cite{SHAMS2021114892} use various machine learning methods to predict wind and solar curtailment using historical demand, generation, and imports. Gorka and Roald \cite{gorka2024caiso} develop gradient-boosted tree classifiers for daytime solar curtailment, whereas Hadian and Naderkhani \cite{HADIAN2026102496} develop a wavelet-augmented Transformer for VRE curtailment forecasting, incorporating operational records, lagged curtailment, and calendar information. Eom \textit{et al.} \cite{EOM2026140569} further integrate weather information to forecast hourly curtailment in the context of hydrogen production planning. 

Parallel lines of research connect curtailment to operational and market decision-making rather than forecasting it directly. For example, Li \textit{et al.} develop a joint bidding strategy for a co-located wind farm and battery energy storage system to reduce curtailment while enabling energy arbitrage 
\cite{li2023curtailment}. Choi et \textit{al.} use SCADA and curtailment signals to optimally allocate turbine setpoints \cite{choi2025farm}, whereas Wang et \textit{al} \cite{wang2026marketsignals} incorporate curtailment information into market-informed turbine maintenance scheduling. These studies demonstrate the relevance of curtailment information for operational and market decisions, but focus primarily on optimizing decisions under assumed or observed curtailment conditions rather than forecasting future curtailment events.

Taken together, the aforementioned studies have advanced data-driven curtailment prediction and demonstrated the relevance of curtailment information for operational decision-making. However, an important practical consideration not consistently addressed is the availability of input information at the time forecasts are issued. In particular, day-ahead curtailment forecasting requires restricting model inputs to information available \textit{before} the day-ahead market closes. Moreover, generating a complete set of hourly curtailment predictions for the subsequent operating day (00:00 to 23:00) from a fixed forecast origin imposes a stringent forecasting requirement: all predictions must be generated without access to observations from the target operating day. This distinction is essential for ensuring that forecasts can inform day-ahead market decisions. However, our survey of the literature suggests that the studies reviewed above do not explicitly evaluate curtailment forecasting under this explicit information-availability and forecast-horizon constraint.

In response, this study develops and evaluates a machine learning framework for day-ahead prediction of renewable curtailment events using publicly accessible grid, market, and weather information. The main contributions are as follows:
\begin{itemize}[leftmargin=*]
\item 
We formulate day-ahead renewable curtailment event prediction as a fixed-origin, 24-hour sliding-window classification task under an explicit pre-market-closure information constraint. Prior to market closure, hourly curtailment predictions are generated for the following day (00:00–23:00), using only information available at forecast issuance.
We then compare a suite of statistical, ensemble, and deep learning classifiers using  diverse spatial and temporal features derived from publicly accessible generation, load, economic, weather, and calendar data.

\item We conduct a comprehensive empirical evaluation using two years of historical CAISO data, including a full year of rolling out-of-sample testing. We benchmark predictive performance against multiple baseline approaches and investigate predictive performance, feature importance, temporal patterns, and implications for grid operations. 

\end{itemize}

The remainder of the paper is organized as follows. Section II describes the datasets. Section III introduces the modeling approach and algorithm. Section IV presents our experiments, followed by Section V where the main results and analyses are derived. Section VI concludes the paper and outlines future directions of research.

\section{Data Description} \label{sec:data}
We extract two years of data about curtailment, generation, load, and electricity pricing for CAISO via the Gridstatus API \cite{gridstatus2025api}. Weather data from NOAA's GFS system is obtained from Google Earth \cite{NOAA2025GFS}. 
The main curtailment prediction dataset has hourly resolution and spans August 2023–July 2025. The estimation histories of auxiliary forecasting models are described separately below.



\subsection{Curtailment Data}
CAISO releases hourly wind and solar curtailment data for the previous day
, and releases its total generation in real time every 5 minutes, which is aggregated to hourly frequency. We sum wind and solar curtailment into one VRE curtailment variable, which we denote as $C_t$ (\unit{\mega\watt}). Then, we define the relative curtailment, $\rho_t$, as:
\begin{equation}
    \rho_t = \frac{C_t}{G_t}, 
\end{equation}
where $G_t$ (\unit{\mega\watt}) is the total scheduled generation from all sources. Here, $t$ refers to a date-time index. Whenever relevant, we will replace $t$ by a combined daily and hourly index, that is, $t\equiv(d,h)$. Equivalently, we would have $\rho_t=\rho_{d,h}$. 
Relative curtailment at hour $t$, denoted by $\rho_t$, is the target forecast variable. 

\begin{figure}[]
    \centering
\includegraphics[width=1\linewidth, trim = 0 2.5cm 0 0]{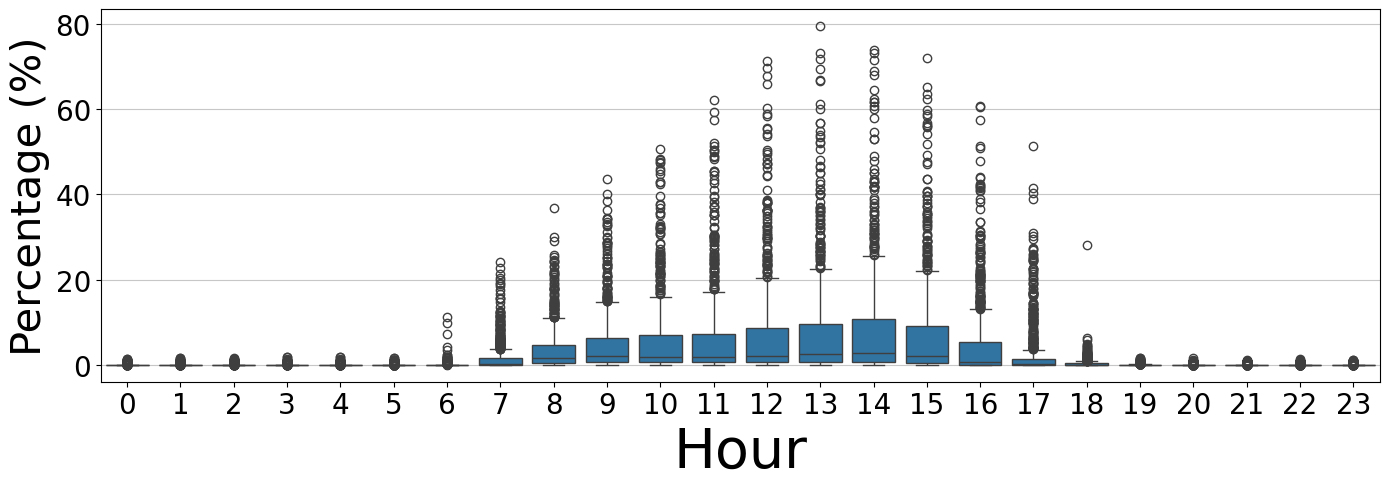}
    \caption{Relative curtailment $\rho_t$ in CAISO by hour-of-day from August 2023 to July 2025.} 
    \label{fig:percenthourly}
\end{figure}

Figure \ref{fig:percenthourly} shows the distribution of $\rho_t$ by hour-of-day over the study period from August 2023 to July 2025. For CAISO (and many electric systems), curtailment is relatively low during night-time hours and gradually increases during daylight hours. The average two-year curtailment in CAISO is about 2\%, but can increase to up to 80\% at times. 

\subsection{Wind and Solar Generation}
\label{sec:windsolar}
Hourly day-ahead forecasts of wind ($W_{Z, t}$ in \unit{\mega\watt}) and solar generation ($S_{Z, t}$ in \unit{\mega\watt}) for CAISO and its trading hubs 
(NP15, SP15, ZP26), issued by CAISO \cite{stewart2021briefing}, are used as input features. 
Hereinafter, we denote by $Z$ an arbitrary location, be it system-wide (CAISO) or one of the trading hubs (NP15, SP15, ZP26), that is $Z \xrightarrow{}$ CAISO, NP15, SP15, ZP26.

\subsection{Load}
\label{sec:load}
Day-ahead forecasts of load ($L_{Z,t}$, \unit{\mega\watt}) for CAISO and its trading hubs (NP15, SP15, ZP26), issued by CAISO \cite{gridstatus2025load}, are also used as input features. 

\subsection{True Generation}
\label{sec:generation}
Hourly ``true generation'' $T_t$ (\unit{\mega\watt}) is defined as CAISO’s in-market fuel resources excluding grid-scale battery dispatch and imports. 
It comprises all generation from solar, wind, geothermal, biomass, biogas, hydro, natural gas, nuclear, and coal sources. Five-minute real time CAISO measurements are aggregated to hourly frequency. 

For use in our curtailment prediction model, we produce rolling day-ahead forecasts of $T_t$ using an autoregressive integrated moving average model with exogenous variables (ARIMA-X). These models are themselves retrained on a rolling basis. 
Specifically, let \(T_{d,h}\) denote the true generation at hour \(h\) on day \(d\). Then, the day-ahead forecast model for true generation is specified as follows:
\begin{equation}
\begin{aligned}
\hat{T}_{d,h}
={}& \phi_0
+ \sum_{i=1}^{p} \phi_i T_{d,h-i}
+ \sum_{j=1}^{q} \theta_j \varepsilon_{d,h-j} \\
&+ \beta_1 T_{d-1,h}
+ \beta_2 L_{\text{CAISO},d,h}
+ \beta_3 S_{\text{CAISO},d,h} \\
&+ \beta_4 H_h + \varepsilon_{d,h},
\qquad h=1,\dots,24.
\end{aligned}
\end{equation}
where \( \{\phi_i\} \) and \( \{\theta_j\} \) denote the auto-regressive and moving-average coefficients, respectively, whereas 
\(T_{d-1,h}\) denotes the true generation at the same hour on the previous day, to capture daily seasonality. The exogenous features 
\({L}_{\text{CAISO},d,h}\) and \({S}_{\text{CAISO},d,h}\) denote the day-ahead load and solar forecasts for CAISO, respectively, whereas $H_h$ is an hour-of-day indicator variable and \( \varepsilon_{d,h} \) is a stochastic error term. 
We experimented with various model configurations 
and found that a model order of $p = q = 1$, with a training length of 7 days yielded a sufficiently accurate performance. 

\subsection{Natural Gas}
\label{sec:naturalgas}
System-wide natural gas production $N_t$ (\unit{\mega\watt}) is found to have a moderate correlation with $\rho_t$ ($-0.4$ on a Pearson scale). CAISO reports natural gas generation in five-minute intervals, which we aggregate to hourly frequency. 
We produce day-ahead forecasts of \(N_t\)  using an ARIMA-X\((1,1,1)\) model with the same exogenous variables to those used for the true generation, as described in Section~\ref{sec:generation}. 


\subsection{Fuel Price}
\label{sec:fuelprice}
Regional fuel prices, denoted as $F_{NP15, t}, F_{SP15, t}, F_{ZP26, t}$, all in \unit{\$\per\MMBtu}, are also used as inputs for curtailment prediction. For NP15, fuel prices from BANC (Balancing Authority of Northern California) were used, whereas those from FRSCE1 (Fuel Region of SoCal Citygate) and FRNEVP (Fuel Region of Nevada Power) are used for SP15 and ZP26, respectively. We produce day-ahead forecasts of fuel pricing using a simple na\"ive forecast, assuming fuel prices at day $d$ will persist into day $d+1$. 

\subsection{Locational Marginal Pricing}
Forecasts of the day-ahead locational marginal price ($M_{Z,t}$, \unit{\$\per\mega\watt\hour}) and its components for energy ($E_{Z,t}$, \unit{\$\per\mega\watt\hour}), congestion ($K_{Z,t}$, \unit{\$\per\mega\watt\hour}), and loss ($\ell_{Z,t}$, \unit{\$\per\mega\watt\hour}) for each of the three zones (NP15, SP15, ZP26) are produced and used as inputs to capture the effect of pricing and congestion signals \cite{AzizEzzat02012026}. The forecasts are made via the Lasso-Estimated AutoRegressive (LEAR) model \cite{UnijewskiLEAR2016} trained using three years of 
historical prices regressed on forecasts of load, solar, natural gas and fuel prices. 
The LEAR model can be expressed as:
\begin{equation}
    p_{d,h} = \pmb{\alpha}_d^\top \boldsymbol{\beta}_h + \varepsilon_{d,h}, 
    \qquad h=1,\dots,24,
\end{equation}
where \(p_{d,h}\) denotes the day-ahead electricity price for day \(d\) and hour \(h\in\{1,\dots,24\}\), $\boldsymbol{\beta}_h$ 
denotes an hour-specific vector of regression coefficients, and $\varepsilon_{d,h}$ denotes a zero-mean error term. 
The feature vector $\pmb{\alpha}_d$ contains lagged pricing signals, exogenous forecasts of load, generation, and fuel prices, and day-of-week indicators. 
The parameter vector $\boldsymbol{\beta}_h$ can be either estimated jointly using a Group lasso approach to capture cross-hour block effects, as in \cite{wang2026groupLassoEPF}, or independently for each hour using a standard Lasso regularization, as expressed in (\ref{eq:lear_lasso}).
\begin{equation}
    \widehat{\boldsymbol{\beta}}_h
    =
    \arg\min_{\boldsymbol{\beta}}
    \left\{
        \frac{1}{N}\sum_{d=1}^N
        \bigl(p_{d,h}-\pmb{\alpha}_d^\top\boldsymbol{\beta}\bigr)^2
        + \lambda_h\Vert \boldsymbol{\beta} \Vert_1
    \right\}.
    \label{eq:lear_lasso}
\end{equation}

\subsection{Weather}
NOAA GFS is a global weather prediction model run by the U.S. National Weather Service \cite{noaa2026gfs} which forecasts atmospheric conditions up to 16 days ahead. It is used herein to obtain forecasts of temperature ($\theta_{Z,t}$, \unit{\celsius}), wind speed ($Sp_{Z,t}$, \unit{\metre\per\second}), and downward shortwave radiation ($R_{Z,t}$ , \unit{\watt\per\square\metre}) for each of the trading hubs: NP15, SP15, ZP26. Since CAISO's renewable generation mix is solar-dominated, the location of the largest solar farm in each zone is used to represent the weather for that region.

\subsection{Time and Calendar-based Effects}
One-hot encoding is used for the day of the week, month, and hour to capture potential calendar-based effects:
$w_a \in \{0,1\}, a \in \{1, 2, \dots, 7\}$,
$m_b \in \{0,1\}, b \in \{1, 2, \dots, 12\}$,
$h_c \in \{0,1\}, c \in \{0, 1, \dots, 23\}$.

\section{ML-Based Prediction of Curtailment Events}
\begin{figure}[tbp]
    \centering
    \includegraphics[width=0.8\linewidth]{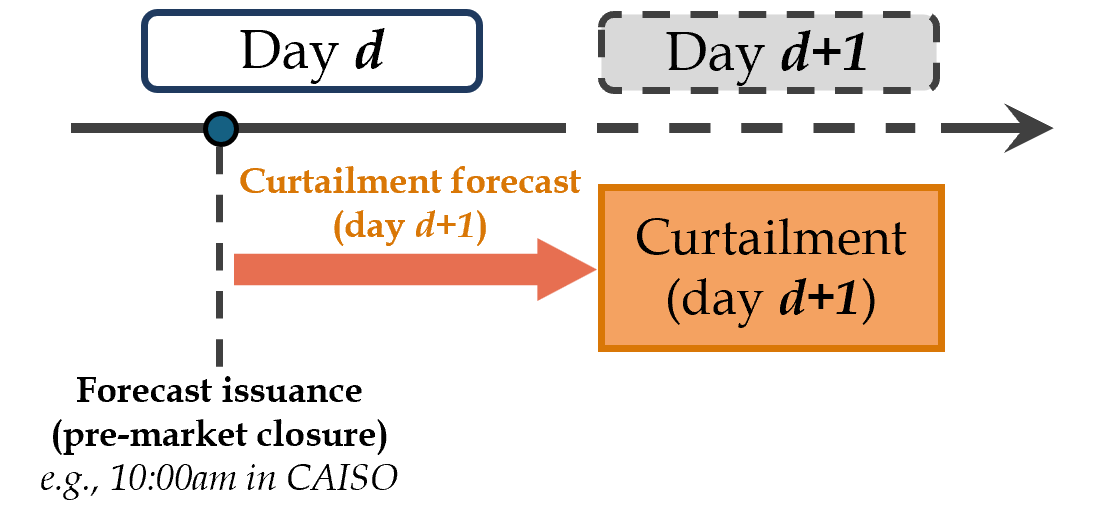}
    \caption{{Day-ahead} curtailment prediction setup, wherein VRE curtailment is predicted using information available up to market closure.} 
    \label{fig:modeldiagram}
\end{figure}

We cast the curtailment prediction problem as a classification task, such that a curtailment event is triggered when curtailment $\rho_{d,h}$ exceeds a predefined threshold. For a threshold $\tau \in \mathcal{T}$, where $\mathcal{T}\subset \mathbb{R}_{\ge 0}$ (e.g., $\mathcal{T}\!\!=\!\!\{0,10^{-4},10^{-3}\}$),
curtailment event data is constructed as:
\begin{equation}
y_{d,h}^{(\tau)} \;=\; \mathds{1}\!\big[\, \rho_{d,h} \;>\; \tau \,\big].
\end{equation}
Higher thresholds correspond to a stricter curtailment definition. In this study, we use three threshold settings, namely $\tau \in \{0.0000, 0.0001, 0.0010\}$. For each threshold $\tau$, the goal is to learn a classifier that predicts whether curtailment exceeds $\tau$ on the next-day horizon, as seen in Figure \ref{fig:modeldiagram}.

Let $\mathbf{x}_{d,h}\in\mathbb{R}^p$ denote the feature vector available day-ahead. In addition to the input features introduced in Section \ref{sec:data}, we define lagged curtailment features 
from two and seven days prior to forecast issuance, namely $\rho_{d-2,h}$ and $\rho_{d-7,h}$. This is to capture daily and weekly seasonality, respectively. Since curtailment at previous day $\rho_{d-1,h}$ is not available for use by the model, we consider $\rho_{d-2,h}$ as a proxy of daily seasonality.


Then, for each threshold $\tau$, we seek a day-ahead classifier that maps information 
to an hour-specific curtailment indicator. 
Hence, the feature vector is defined as: 
\begin{equation}
\begin{aligned}
\mathbf{x}_{d,h}
\;=\;
\Big[&
\underbrace{\rho_{d-2,h},\ \rho_{d-7,h}}_{\text{Lagged curtailment}},\\
&\underbrace{\{W_{Z,d,h},S_{Z,d,h},L_{Z,d,h}\}^{\text{CAISO}}_{Z\in\mathcal{Z}}}_{\text{Wind \& Solar Generation and Load}},\\
&\underbrace{\widehat{T}_{d,h},\ \widehat{N}_{d,h}}_{\text{Total and Natural Gas Generation}},\\
&\underbrace{\{\widehat{F}_{Z,d,h}, \widehat M_{Z,d,h},\widehat E_{Z,d,h},\widehat K_{Z,d,h},\widehat \ell_{Z,d,h}\}_{Z\in\mathcal{Z}'}}_{\text{Economic and Market Signals}},\\
&\underbrace{\{\theta_{Z,d,h},Sp_{Z,d,h},R_{Z,d,h}\}^{\text{GFS}}_{Z\in\mathcal{Z}'}}_{\text{Weather Effects}},\\
&\underbrace{w_d,\ m_d,\ h_d}_{\text{Calendar Effects}}
\Big]^\top \in \mathbb{R}^p,
\end{aligned}
\label{eq:features}
\end{equation}
where $\mathcal{Z}:=\{\text{CAISO},\text{NP15},\text{SP15},\text{ZP26}\}$ and $\mathcal{Z}':=\{\text{NP15},\text{SP15},\text{ZP26}\}$. Here, the components of $\mathbf{x}_{d,h}$ include: (\textit{i}) lagged curtailment signals $\rho_{d-2,h}$ and $\rho_{d-7,h}$; 
(\textit{ii}) the exogenous features of generation, load, pricing, and weather effects as previously described in Section \ref{sec:data}, and (\textit{iii}) calendar encodings for day-of-week $w_d\in\{0,1\}^7$, month $m_d\in\{0,1\}^{12}$, and hour $h_d\in\{0,1\}^{24}$. Note that the ``hat'' notation denotes a self-generated forecast (e.g., $\hat{N}_{d,h}$ is our in-house forecast of natural gas production, ${N}_{d,h}$). All features, along with their nomenclature and description, are described in detail in Table \ref{tab:nom}. 
\begin{table}[t]
    \centering
    \caption{Nomenclature of key variables and parameters.}
    \label{tab:nom}
    \renewcommand{\arraystretch}{1.0}
    \setlength{\tabcolsep}{3pt}

    \begin{tabularx}{\columnwidth}{
        @{}c >{\RaggedRight\arraybackslash}X@{}
    }
        \hline\hline
        \textbf{Notation} & \textbf{Definition} \\
        \hline
        $\tau \in \mathcal{T}$
        & Curtailment Thresholds \\

        $C_t$
        & Wind and Solar Curtailment (\unit{\mega\watt}) \\

        $G_t$
        & Total Scheduled Generation (\unit{\mega\watt}) \\

        $\rho_t$
        & Ratio of curtailment to generation \\

        $W_{Z,t}$
        & Wind Generation for region $Z$ (\unit{\mega\watt}) \\

        $S_{Z,t}$
        & Solar Generation for region $Z$ (\unit{\mega\watt}) \\

        $T_t$
        & True Generation (\unit{\mega\watt}) \\

        $N_t$
        & Natural Gas Generation (\unit{\mega\watt}) \\

        $F_{Z,t}$
        & Fuel Price for region $Z$ (\unit{\$\per\MMBtu}) \\

        $L_{Z,t}$
        & Load for region $Z$ (\unit{\mega\watt}) \\

        $M_{Z,t}$
        & LMP for region $Z$ (\unit{\$\per\MWh}) \\

        $E_{Z,t}$
        & Energy Component of LMP for region $Z$
          (\unit{\$\per\MWh}) \\

        $K_{Z,t}$
        & Congestion Component of LMP for region $Z$
          (\unit{\$\per\MWh}) \\

        $\ell_{Z,t}$
        & Loss Component of LMP for region $Z$
          (\unit{\$\per\MWh}) \\

        $\theta_{Z,t}$
        & Air temperature for region $Z$ (\unit{\celsius}) \\

        $Sp_{Z,t}$
        & Wind Speed for region $Z$ (\unit{\metre\per\second}) \\

        $R_{Z,t}$
        & Downward shortwave radiation for region $Z$
          (\unit{\watt\per\square\metre}) \\
        \hline\hline
    \end{tabularx}
\end{table}

Given the feature $\mathbf{x}_{d,h}$, our goal is to learn a threshold-specific decision function denoted by $f^{(\tau)}:\mathbb{R}^p\rightarrow\mathbb{R}$ which is used to obtain a day-ahead hourly curtailment score:
\begin{equation}
s^{(\tau)}_{d,h} \;=\; f^{(\tau)}(\mathbf{x}_{d,h}),
\end{equation}
where the functional form of $f^{(\tau)}(\cdot)$ depends on the chosen ML method (to be discussed in Section \ref{sec:experiments}). Scores are converted to binary predictions through a thresholding rule:
\begin{equation}
\hat{y}^{(\tau)}_{d,h}
\;=\;
\mathds{1}\!\left[\, s^{(\tau)}_{d,h} \ge \kappa^{(\tau)} \,\right],
\end{equation}
where $\kappa^{(\tau)}\in\mathbb{R}$ is a decision cutoff (e.g. $\kappa^{(\tau)} = 0.5$ 
when $s^{(\tau)}_{d,h}$ is a probability). 

\subsection{A Rolling Window Prediction Procedure}
\begin{figure*}[t]
    \centering
    \includegraphics[width=.6\linewidth]{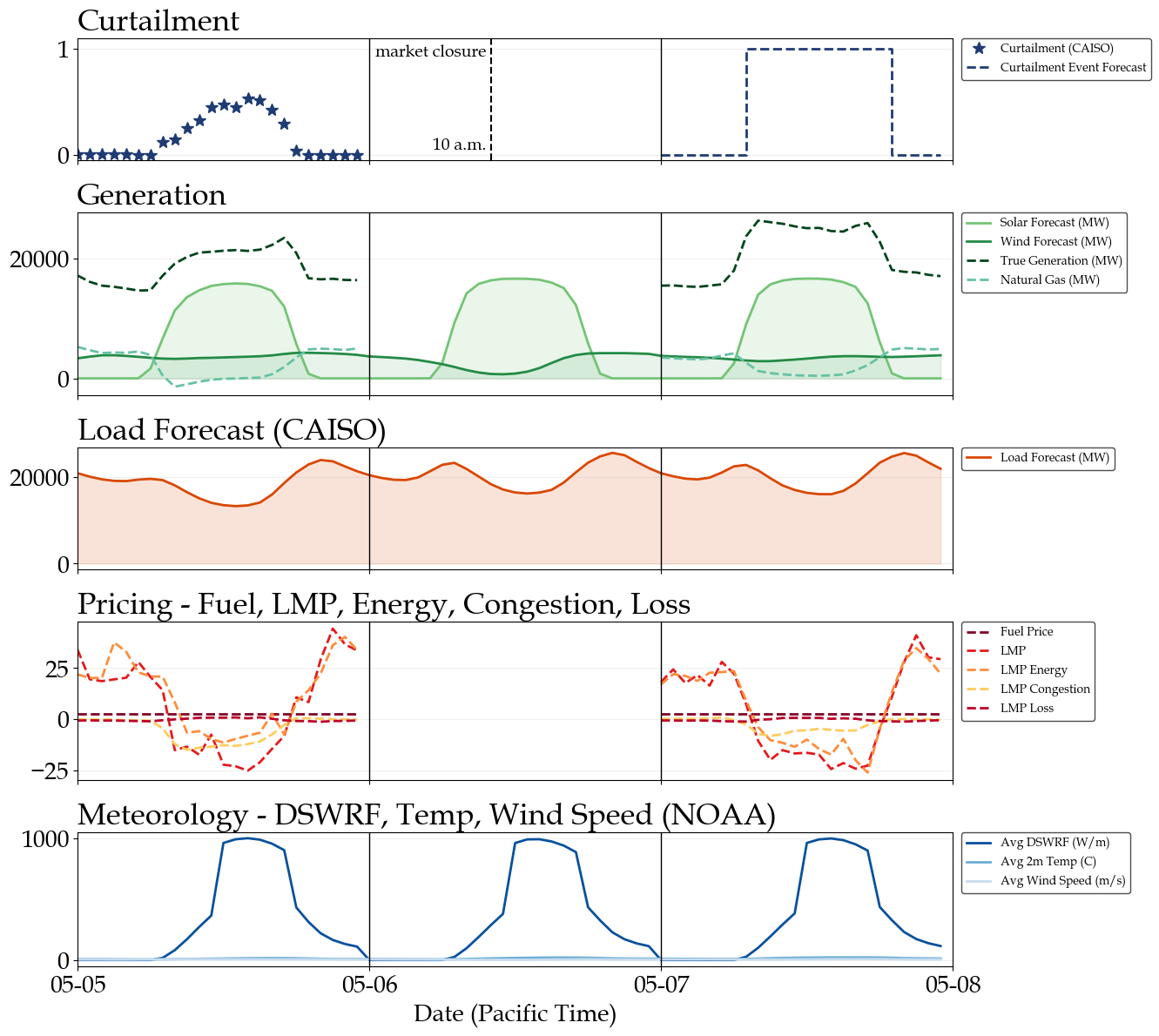}
    \caption{Daily Overview of the curtailment prediction task. The model trains on a year of data: pricing forecasts made from two days before, historical curtailment data up to two days before, and the rest of the features are forecast the day before. 
    The solid lines represent forecasts or information released by CAISO or NOAA, whereas dashed lines represent our self-generated forecasts.}
    \label{fig:forecastdescription}
\end{figure*}

Evaluating the model in Section III-A on a test set yields an hourly forecast for the day-ahead system curtailment. A representative example is presented in Figure \ref{fig:forecastdescription}, where dashed lines represent our self-generated forecasts, while solid lines represent information (or forecasts) released by CAISO or NOAA that is available day ahead. 
The model is required to generate the forecasts of curtailment events. 
However, curtailment and pricing data for the current day is not yet available at that time. Therefore, only forecast data can be used to inform the day-ahead model, which explains the gaps in the curtailment and pricing signals.

This procedure produces hourly curtailment predictions using a rolling training window and information-availability rules. 
For each prediction day $d$, the training period is $W=365$ days, $\mathcal{D}_{\text{train}}=\{d-W,\dots,d-1\}$, and it constructs hourly training examples $(\mathbf{x}_{d',h},y^{(\tau)}_{d',h})$ for every day $d'\in\mathcal{D}_{\text{train}}$ and hour $h\in\{1,\dots,24\}$. It then constructs next-day features $\{\mathbf{x}_{d,h}\}_{h=1}^{24}$. 
For each threshold $\tau\in\mathcal{T}$ (defines the binary label $y^{(\tau)}$), the algorithm trains a classifier $f^{(\tau)}\in\mathcal{F}$ on the resulting training set, and computes hourly scores $s^{(\tau)}_{d,h}=f^{(\tau)}(x_{d,h})$. Finally, it converts scores into binary predictions using the cutoff rule $\hat{y}^{(\tau)}_{d,h}=\mathds{1}\!\left[s^{(\tau)}_{d,h}\ge \kappa^{(\tau)}\right]$, yielding next-day curtailment flags for all hours and thresholds. This procedure is explained in Algorithm \ref{alg:sliding_window}.
\begin{algorithm}[tbp]
\caption{Day-Ahead Curtailment Prediction: Sliding Window Implementation}
\label{alg:sliding_window}

\algrenewcommand{\algorithmicindent}{1em}
\par\noindent\rule{\linewidth}{0.4pt}

\begin{algorithmic}[1]
\setlength{\itemsep}{1pt}

\Require threshold set $\mathcal{T}$; training window length $W$; classifier family $\mathcal{F}$; decision cutoff rule $\kappa^{(\tau)}$

\For{each prediction day $d$}
    \State Training days $\mathcal{D}_{\text{train}} \gets \{d-W,\dots,d-1\}$
    \State Construct training set:
    \State \hspace{1em} $\{(\mathbf{x}_{d',h}, y^{(\tau)}_{d',h}) : d'\in\mathcal{D}_{\text{train}},\, h=1,\dots,24\}$
    \State Construct target-day features $\{\mathbf{x}_{d,h}\}_{h=1}^{24}$

    \For{each threshold $\tau \in \mathcal{T}$}
        \State Train classifier $f^{(\tau)}_d \in \mathcal{F}$
        \State Compute score $s^{(\tau)}_{d,h} \gets f^{(\tau)}_d(\mathbf{x}_{d,h})$ for all hours
        \State Predict $\hat{y}^{(\tau)}_{d,h} \gets \mathds{1}\!\left[s^{(\tau)}_{d,h}\ge\kappa^{(\tau)}\right]$ for all hours
    \EndFor
\EndFor

\Ensure Hourly predictions $\{\hat{y}^{(\tau)}_{d,h} : h=1,\dots,24,\, \tau\in\mathcal{T}\}$

\end{algorithmic}
\par\noindent\rule{\linewidth}{0.4pt}
\vspace{-2em}
\end{algorithm}

\section{Experimental Setup and Evaluation Metrics} \label{sec:experiments}
We first describe the experimental setup and the ML approaches used to approximate the decision function $f^{(\tau)}(\cdot)$. This is followed by a description of the evaluation metrics. 

\subsection{Experimental setup} 
Testing data spanned from August 2024 to July 2025, whereas all models were trained on one year before forecast issuance time. 
The following methods are used as the main classifiers to learn the decision function $f^{(\tau)}(\cdot)$: 
\subsubsection{Deterministic Baselines} We first introduce a simple \textit{vanilla baseline} which predicts curtailment occurrence at time $t$ whenever the ``true generation'' forecast exceeds system-level load forecast:
\begin{equation}
\hat{y}_t^{vanilla} \;=\; \mathds{1}\!\left[\hat{T}_t > L_{\mathrm{CAISO},t}\right].
\end{equation}
Another more sophisticated variant of this baseline introduces a scaling factor $f_1$ and predicts curtailment whenever scaled true generation exceeds system-level load forecast:
\begin{equation}
\hat{y}_t^{smart} \;=\; \mathds{1}\!\left[f_1\,\hat{T}_t > L_{\mathrm{CAISO},t}\right].
\end{equation}
We call this the \textit{smart baseline}. A \textit{renewable baseline} is also considered with factor $f_2$, predicting curtailment when scaled wind-plus-solar forecasts exceed system load:
\begin{equation}
\hat{y}_t^{renewable} \;=\; \mathds{1}\!\left[f_2\left(W_{\mathrm{CAISO},t}+S_{\mathrm{CAISO},t}\right) > L_{\mathrm{CAISO},t}\right].
\end{equation}
The scaling factors $f_1$ and $f_2$ were tuned over the period from August 2023 to July 2024 through a linear search over the range 0.1 to 10.1 in increments of 0.1. The best-performing factors in terms of F1 score were 1.1 and 4.6 for threshold 0.001 
for the smart and renewable baselines, respectively.

\subsubsection{Statistical and kernel-based approaches} \textit{Logistic Regression (LR)} serves as a baseline statistical model and is implemented using \texttt{scikit-learn} with standardized inputs. \textit{Support Vector Machine (SVM)} is a kernel-based ML classifier and is also implemented using \texttt{scikit-learn} with a radial basis kernel 
and cost parameter of $C = 5$, 
with probability estimates enabled~\cite{hastie2009elements}.

\subsubsection{Tree and ensemble-based methods} \textit{Random Forest (RF)} is an ensemble of decision trees trained on bootstrap samples. We use the \texttt{scikit-learn} implementation with a standard choice of $500$ trees.  \textit{eXtreme Gradient Boosting (XGBoost)} is a boosting-based ensemble ML method that iteratively adds shallow trees to correct residual errors 
\cite{chen2016xgboost}.

\subsubsection{Deep Learning Methods} We implement a \textit{Multilayer Perceptron (MLP)} using \texttt{scikit-learn}’s feed-forward neural network with four hidden layers (256, 128, 64, 32), learning rate $10^{-3}$, batch size of 256, $L2$ regularization, 
and validation-based early stopping. 
We reserve 10\% of the training window for validation, with training allowed up to 200 iterations and stopped if validation performance does not improve for 20 consecutive iterations. \textit{TabNet} is a more recent deep tabular architecture that learns sparse, sequential feature masks \cite{arik2020tabnetattentiveinterpretabletabular} with parameter settings of $n_d=n_a=8$, $n_{\text{steps}} = 3$, $\gamma = 1.3$. We use the Adam optimizer with a learning rate of $10^{-3}$. 


\subsection{Evaluation Metrics}
To comprehensively benchmark the performance of the models, we employ the following evaluation metrics: Accuracy, F1 score, Precision, and Recall. For a binary classification problem, four components define these metrics: true positives (TP; correctly predicted positive observations, i.e., curtailment above threshold), true negatives (TN; correctly predicted negative observations), false positives (FP; incorrectly predicted positives, i.e., false alarms), and false negatives (FN; incorrectly predicted negatives, i.e., missed curtailments). Accuracy is the proportion of correctly predicted samples $\frac{TP+TN}{TP+TN+FP+FN}$. Precision is defined as $\frac{TP}{TP+FP}$, whereas recall is defined as $\frac{TP}{TP+FN}$. F1 score is the harmonic mean of precision and recall. 
Additionally, the Receiver Operating Characteristic (ROC) curves plot the true positive rate (TPR) against the false positive rate (FPR) as the decision threshold varies, where TPR = \text{Recall} and the true negative rate (TNR, specificity) is $\frac{TN}{TN+FP}$. The AUC summarizes ROC performance on $[0,1]$, with higher values indicating better discrimination. 
The mean and standard deviations of these metrics across all test days (and the count of evaluated days) are reported, along with aggregate confusion matrices. 


\section{Results}
We first present the aggregate prediction results, followed by feature importance analyses and an analysis of predictive performance across operating conditions.

\subsection{Aggregate Performance}
Table \ref{tab:metrics} reports the predictive performance of all models for $\tau \in \{0.0000, 0.0001, 0.0010\}$. Results for SVM, Random Forest, XGBoost, MLP and TabNet are additionally averaged across five random seeds to account for stochastic training. 
Overall, ML-based models consistently outperform baseline models. 
Tree ensembles appear to be the best-performing: XGBoost attains the best accuracy scores at the $10^{-3}$ threshold (accuracy = 0.907, F1 = 0.898), with Random Forest close behind (0.904 / 0.894).
Compared with the strongest deterministic benchmark (Renewable Baseline), XGBoost improves accuracy by 2.95\% and F1 score by 3.7\% at $\tau = 0.001$. The improvements over the Smart Baseline are larger, at 7.97\% and 11.3\%, respectively. These results show that fusing grid, market, and weather information provides predictive value beyond simple generation-versus-load threshold policies. 

\begin{table*}[]
    \centering
    \caption{Predictive performance of various models in day-ahead curtailment forecasting, measured in terms of Accuracy (Acc), F1 score, Recall, and Precision, and grouped by threshold, $\tau$. Bold-faced and underlined values denote
    best and second-best performance, respectively.}
    \label{tab:metrics}
    \setlength{\tabcolsep}{2pt}
    \renewcommand{\arraystretch}{1}

    \begin{tabular*}{\textwidth}{
        @{\extracolsep{\fill}}
        l cccc|cccc|cccc
        @{}
    }
        \hline\hline
        &
        \multicolumn{4}{c|}{\textbf{Threshold} $\tau=0.0$}
        & \multicolumn{4}{c|}{\textbf{Threshold} $\tau=0.0001$}
        & \multicolumn{4}{c}{\textbf{Threshold} $\tau=0.001$} \\
        \cline{2-13}
        
         \textbf{Model}
        & \textbf{Acc} & \textbf{F1}
        & \textbf{Recall} & \textbf{Precision}
        & \textbf{Acc} & \textbf{F1}
        & \textbf{Recall} & \textbf{Precision}
        & \textbf{Acc} & \textbf{F1}
        & \textbf{Recall} & \textbf{Precision} \\
        \hline

        Vanilla Baseline
        & 0.759 & 0.707 & 0.565 & \textbf{0.943}
        & 0.764 & 0.711 & 0.571 & \textbf{0.941}
        & 0.801 & 0.740 & 0.618 & \textbf{0.923} \\

        Smart Baseline
        & 0.810 & 0.786 & 0.676 & \underline{0.937}
        & 0.815 & 0.789 & 0.683 & \underline{0.934}
        & 0.840 & 0.807 & 0.729 & 0.904 \\

        Renewable Baseline
        & 0.869 & 0.863 & 0.803 & 0.933
        & 0.870 & 0.862 & 0.803 & 0.930
        & 0.881 & 0.866 & 0.839 & 0.895 \\

        Logistic Regression
        & 0.873 & 0.872 & 0.842 & 0.904
        & 0.876 & 0.874 & 0.841 & 0.908
        & 0.889 & 0.875 & 0.847 & 0.905 \\

        SVM
        & 0.896 & \underline{0.900} & \underline{0.898} & 0.900
        & 0.899 & \underline{0.901} & \underline{0.898} & 0.903
        & 0.901 & 0.892 & \underline{0.889} & 0.896 \\

        Random Forest
        & \underline{0.900} & \underline{0.900} & 0.882 & 0.920
        & \underline{0.901} & \underline{0.901} & 0.884 & 0.919
        & \underline{0.904} & \underline{0.894} & 0.881
        & \underline{0.907} \\

        XGBoost
        & \textbf{0.903} & \textbf{0.905} & \textbf{0.899} & 0.911
        & \textbf{0.903} & \textbf{0.903} & \textbf{0.899} & 0.910
        & \textbf{0.907} & \textbf{0.898} & \textbf{0.896} & 0.901 \\

        MLP
        & 0.881 & 0.885 & 0.877 & 0.890
        & 0.884 & 0.885 & 0.876 & 0.894
        & 0.891 & 0.881 & 0.877 & 0.885 \\

        TabNet
        & 0.868 & 0.868 & 0.841 & 0.896
        & 0.873 & 0.871 & 0.843 & 0.901
        & 0.885 & 0.871 & 0.852 & 0.892 \\

        \hline\hline
    \end{tabular*}
\end{table*}

\subsection{Daily Performance}
\begin{figure}[]
    \centering
    \includegraphics[width=1\linewidth]{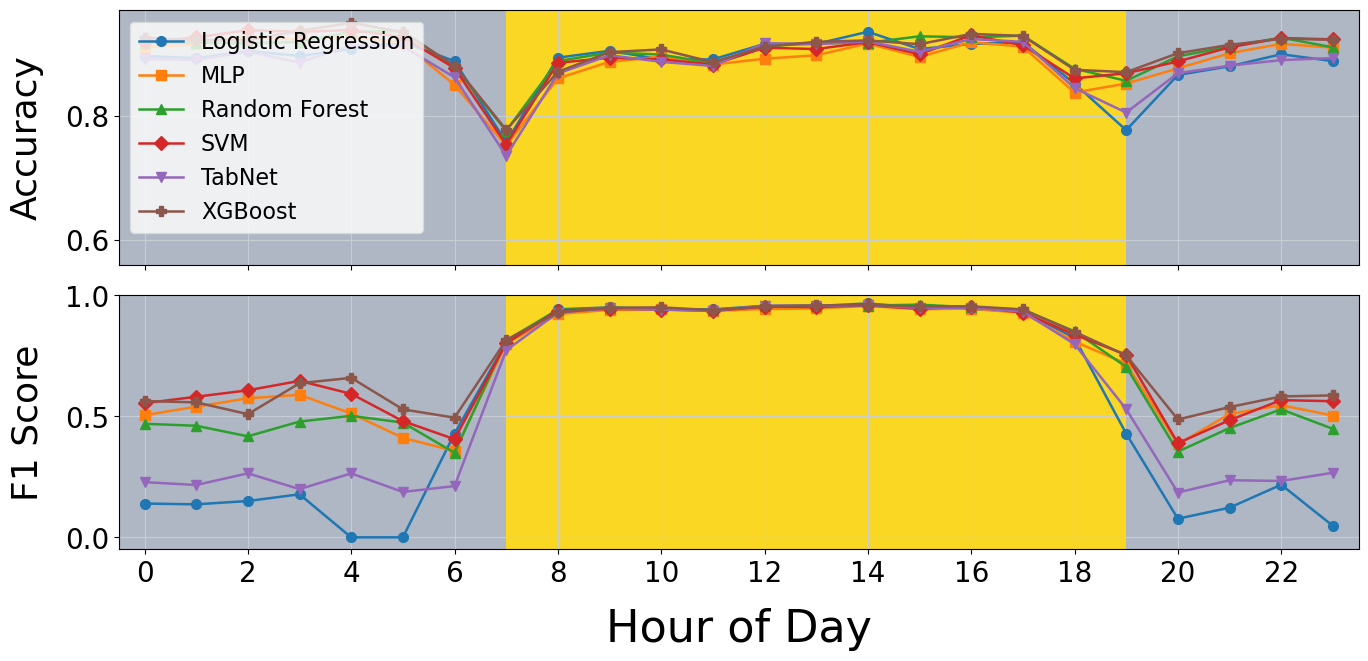}
    \caption{Average hourly accuracy and F1 score for $\tau=0.001$, averaged across random seeds. Yellow and gray shading indicate daytime and nighttime hours, respectively.}
    \label{fig:dailyperf}
\end{figure}

Figure \ref{fig:dailyperf} shows the average hourly accuracy and F1 score within a day for each model at $\tau=0.001$. 
F1 scores degrade during nighttime hours, albeit to varying degrees across models. 
During nighttime hours (20:00 - 6:00), curtailment is more local, that is, driven by transmission congestion rather than system-wide oversupply. 
Furthermore, between 20:00 and 6:00. the average percentage of power curtailed from wind is 96.24\%. Together with the low positive-class prevalence in those hours (with the nighttime hours of 20:00 to 6:00 contributing 1.05\% of all total power curtailed), this may explain the observed nighttime degradation.  
All models, and especially Logistic Regression and TabNet, degrade around sunrise and sunset, when rapidly changing solar output makes curtailment occurrence more ambiguous, making them harder to predict. This calls for a regime-switching approach that adapts to system-dependent transitions, as is common in the energy forecasting literature 
\cite{ezzat2019spatio}.

Across the day-night cycle, XGBoost, and to a lesser extent SVM, exhibit the smallest performance degradation in terms of F1 scores, suggesting reduced sensitivity to diurnal regime shifts. 
In contrast, Logistic Regression and TabNet show the most pronounced nighttime F1 degradation despite high nighttime accuracy, consistent with conservative positive-class decisions under strong class imbalance and potential regime-dependent score calibration: Logistic Regression is limited to a single global linear boundary, while TabNet, which is trained with validation monitoring based on ranking-oriented criteria, may yield well-ordered scores that nonetheless remain below a fixed cutoff. 
\begin{figure}[tbp]
    \centering
\includegraphics[width=1\linewidth, trim = 0 1cm 0 0]{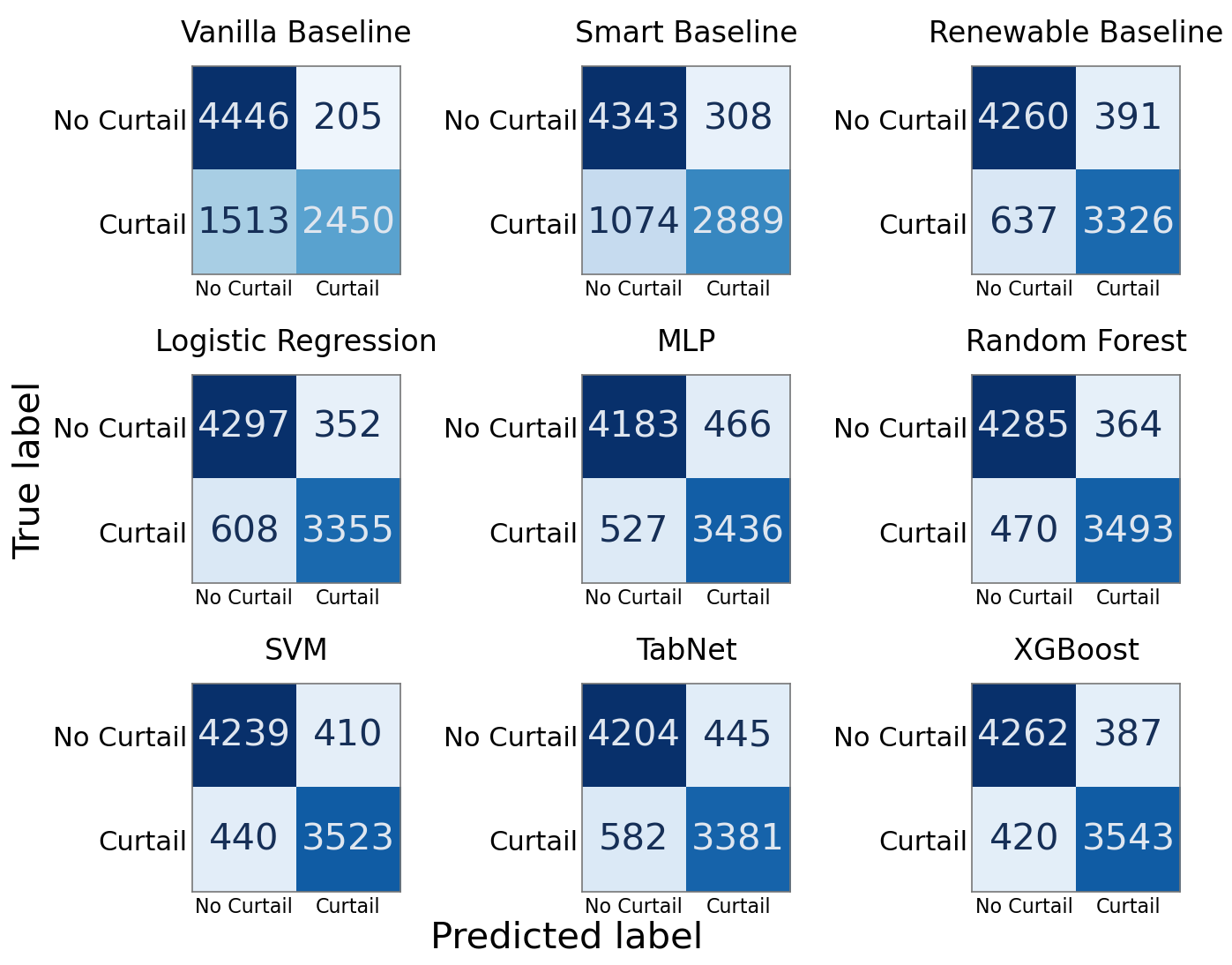}
    \caption{Confusion matrices for $\tau = 0.001$.} 
    \label{fig:cm}
\end{figure}

\subsection{Connection to Operational Decisions in Electric Grids}
The performance of the baseline policies highlights an important characteristic of curtailment prediction. While the Vanilla Baseline performs poorly, the Smart Baseline achieves comparatively higher accuracy and F1 scores. 
Figure \ref{fig:cm} shows the confusion matrices for all the models at $\tau=0.001$. Here, the prediction for true generation appears to be systematically less than load, causing the Vanilla Baseline to consistently 
commit more false negatives. Meanwhile, the Smart Baseline attains the second lowest recall among all models across all other thresholds, indicating that frequent curtailment events are still being missed.

To complement accuracy and F1, we also report balanced accuracy (BA) and the Matthews correlation coefficient (MCC), which provide additional information about predictive performance across both classes. 
BA is a class-weighted metric that ranges from $0$ to $1$ and is defined as the arithmetic mean of per-class recall. MCC, on the other hand, ranges from $-1$ to $1$, measuring correlation between observed and predicted class labels.  
Higher values indicate better classification performance for both metrics.
Table~\ref{tab:ba_mcc} reports these metrics at $\tau=0.001$. XGBoost achieves the highest BA ($0.9054$) and MCC ($0.8113$), followed by RF and SVM. Taken together, the BA and MCC values for these methods 
indicate that the superior performance of the leading models is not solely attributable to the majority class. 
\begin{table}[t]
    \color{black}
    \centering
    
\caption{{Balanced accuracy (BA) and Matthews correlation coefficient (MCC) at $\tau=0.001$. Bold-faced and underlined values denote best and second-best performance, respectively.}}
    \label{tab:ba_mcc}
    \renewcommand{\arraystretch}{1.05}
    \setlength{\tabcolsep}{5pt}
    \begin{tabular*}{\columnwidth}{@{\extracolsep{\fill}}lcc@{}}
        \toprule
        \textbf{Model} & \textbf{BA} & \textbf{MCC} \\
        \midrule
        Vanilla Baseline    & 0.787 & 0.619 \\
        Smart Baseline      & 0.831 & 0.684 \\
        Renewable Baseline  & 0.878 & 0.760 \\
        \midrule
        Logistic Regression & 0.885 & 0.776 \\
        SVM                 & 0.900 & 0.801 \\
        Random Forest       & \underline{0.902} & \underline{0.805} \\
        XGBoost             & \textbf{0.905} & \textbf{0.811} \\
        MLP                 & 0.883 & 0.768 \\
        TabNet              & 0.879 & 0.760 \\
        \bottomrule
    \end{tabular*}
\end{table}


From a renewable producer's perspective, we assume the economic losses associated with curtailment prediction to be highly asymmetric, with False Negatives (failing to predict curtailment that actually occurs) often more damaging than False Positives (predicting curtailment that does not materialize). A False Negative corresponds to the asset owner anticipating an unconstrained grid and offering energy accordingly, only to face congestion or oversupply in real time. 
 By contrast, a False Positive primarily creates an opportunity cost. For example, an emerging literature uses curtailment and negative pricing signals as opportunities for asset management \cite{Orla, wang2026marketsignals, mieth2026strategic}. In other words, if a producer anticipates curtailment and defensively self-curtails, schedules maintenance, or reduces day-ahead offers, but the grid ultimately remains unconstrained, the loss is only bounded by the foregone energy revenue. 

From the system operator's standpoint, it can be argued that the asymmetry is most naturally described in terms of energy deficits versus surpluses relative to the day-ahead plan. In the convention used here (positive class corresponds to curtailment), a False Negative yields an unexpected shortfall in deliverable VRE and can require costly redispatch or even threaten reliability. By contrast, a False Positive leads to a surplus of deliverable energy relative to the plan and is therefore a "safe failure",
albeit with an economic cost due to over-commitment of other resources \cite{Haupt2019forecast}. 

We also find that, for most models, precision tends to be higher than recall, meaning that models perform better with minimizing false positives. 
Notably, these results are generated using a fixed probability threshold $\kappa = 0.5$ across all models. In that regard, this fixed cutoff should be interpreted as a common reference for model comparison rather than an optimized decision rule for renewable producers or system operators. Consequently, stakeholder-specific probability cutoffs could be selected by accounting for the relative costs of false positives and false negatives, 
 as in the active literature on value-oriented forecasting \cite{ghazanfariharandi2025value}. We leave this for future work. 

\subsection{ROC and AUC Analysis}
\begin{figure}[tbp]
    \centering
    \includegraphics[width=1\linewidth]{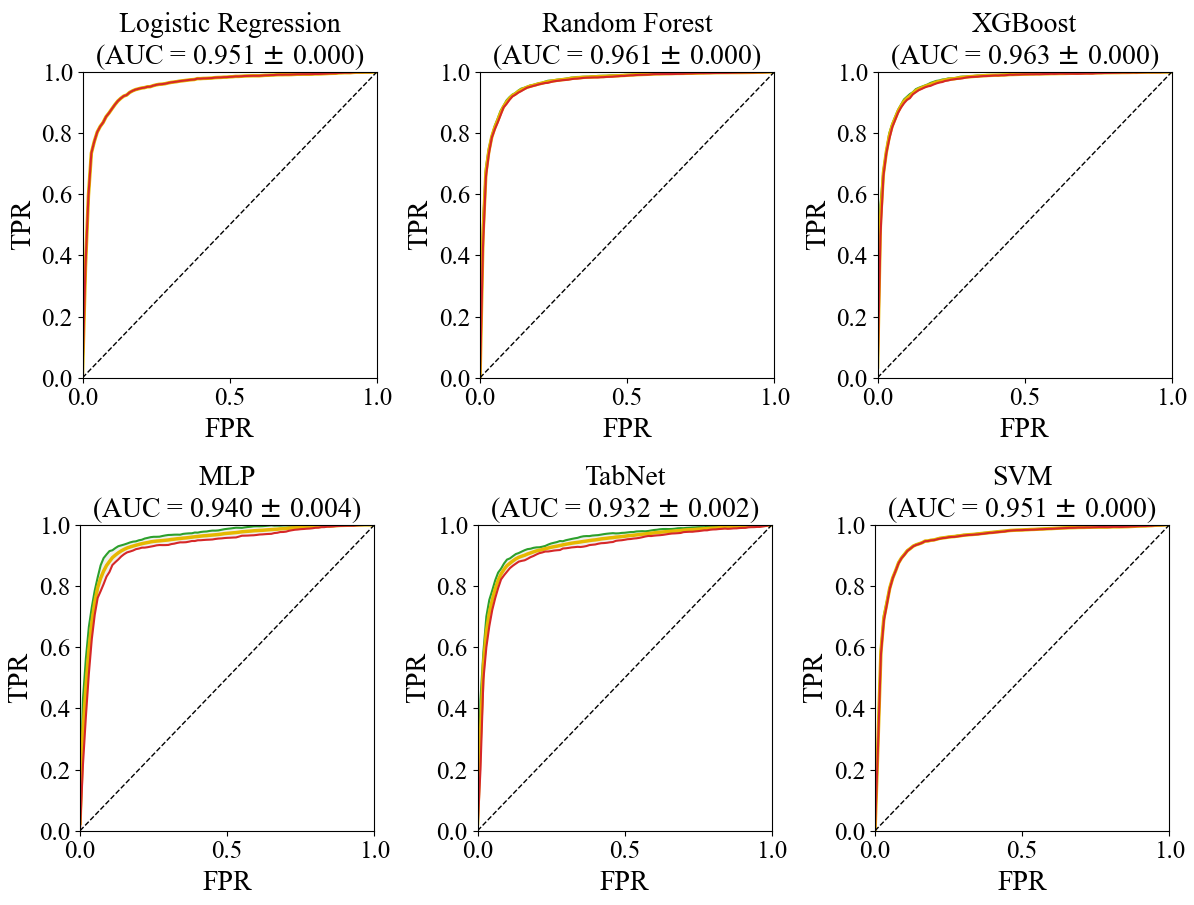}
    \caption{ROC Curve for Threshold 0.001 with $\pm 3\sigma$ deviations, averaged across random seeds.}
    \label{fig:roc}
\end{figure}
The comparative analysis of the ROC curves shown in Figure \ref{fig:roc} reveals that tree-based ensemble methods, specifically XGBoost and RFs, consistently deliver superior predictive performance, achieving AUC scores of approximately 0.96 across all curtailment thresholds. Deep learning approaches (MLP, TabNet) as well as kernel-based methods (SVM) and Logistic Regression demonstrate strong competitiveness, slightly trailing the leading ensembles with AUCs in the 0.93-0.95 range. 
Crucially, the narrow ($\pm 3 \sigma$) deviation bands generated by resampling with replacement 100 times indicate the model’s score ordering is internally consistent and not very sensitive to small resamplings of the hourly test set. 

\subsection{Feature Importance Analysis}
We undertake feature importance using the RF classifier since it has a naturally interpretable structure while being one of the best performing models. 
We compute a mean normalized importance score as follows. Let $I_{d,m,j}\ge 0$ denote the Gini importance assigned by the Random Forest model $m$
to feature $j$ on test day $d$. First normalize importances within each $(d,m)$ so that
they sum to one:
\begin{equation}
I^{\mathrm{norm}}_{d,m,j}
\;=\;
\frac{I_{d,m,j}}{\sum_{k=1}^{p} I_{d,m,k}},
\end{equation}
where the sum is over the total $p$ features. The reported global
importance for feature $j$ is then the average of these normalized values across all
the days:
\begin{equation}
\begin{aligned}
\bar{I}_j
&= \frac{1}{|\mathcal{B}_j|}
   \sum_{(d,m)\in\mathcal{B}_j}
   I^{\mathrm{norm}}_{d,m,j}, \\
\mathcal{B}_j
&= \bigl\{(d,m):
   I^{\mathrm{norm}}_{d,m,j}\ \text{recorded}\bigr\}.
\end{aligned}
\end{equation}

\begin{figure}[tbp]
    \centering
    \includegraphics[width=1\linewidth]{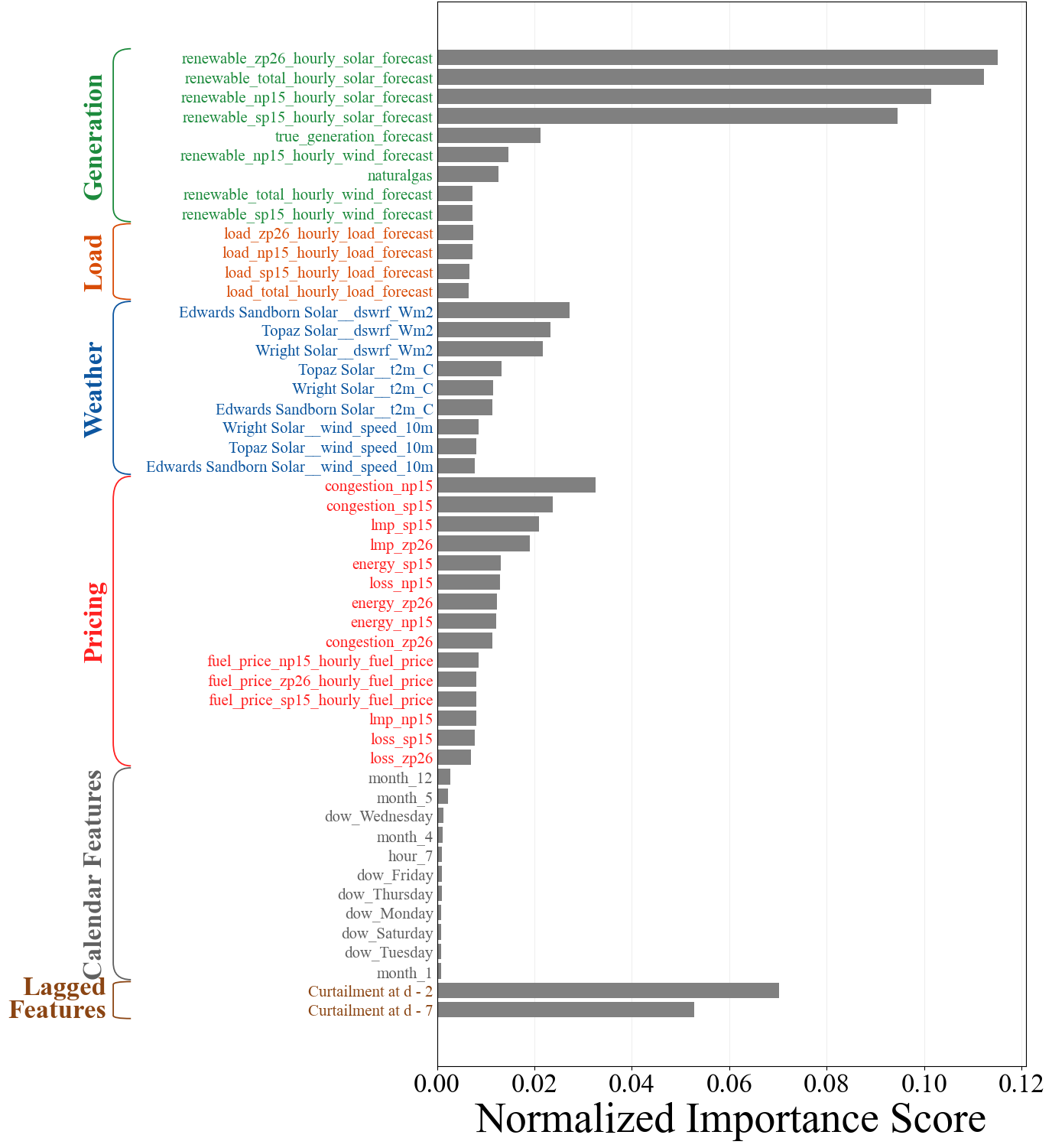}
    \caption{Normalized Feature Importance using the RF model. 
    Generation (especially solar) features are, by far, the most important, followed by Lagged Variables and Pricing information. Weather, Load, and Calendar Features tend to have a lower, but still meaningful, contribution.}
    \label{fig:importances}
\end{figure}
Figure \ref{fig:importances} shows the normalized Gini importance scores of all features, grouped into their respective categories: generation, load, weather, pricing, calendar, and lagged features. The analysis identifies regional solar generation as the dominant predictive drivers, vastly outweighing load, pricing, and meteorological variables. It is also noticeable that spatial effects play a considerable role, as evidenced by the importance of $S_{ZP26}$ (mean 0.115) compared to the aggregate system-solar forecast (0.112). These importances suggest that curtailment may be driven by specific oversupply conditions within specific congestion zones rather than a simple system-wide generation-to-load imbalance. Lagged features appear to be the highest-ranking non-generation features. This may point to seasonal effects where low load demand coincides with high renewable output. It is important to note, however, that these results provide a model-specific indication of predictive relevance and should not be interpreted as necessarily establishing causal relationships. 

\subsection{Capturing Complex System Interactions}
\begin{figure}[tbp]
    \centering
    \includegraphics[width=1\linewidth]{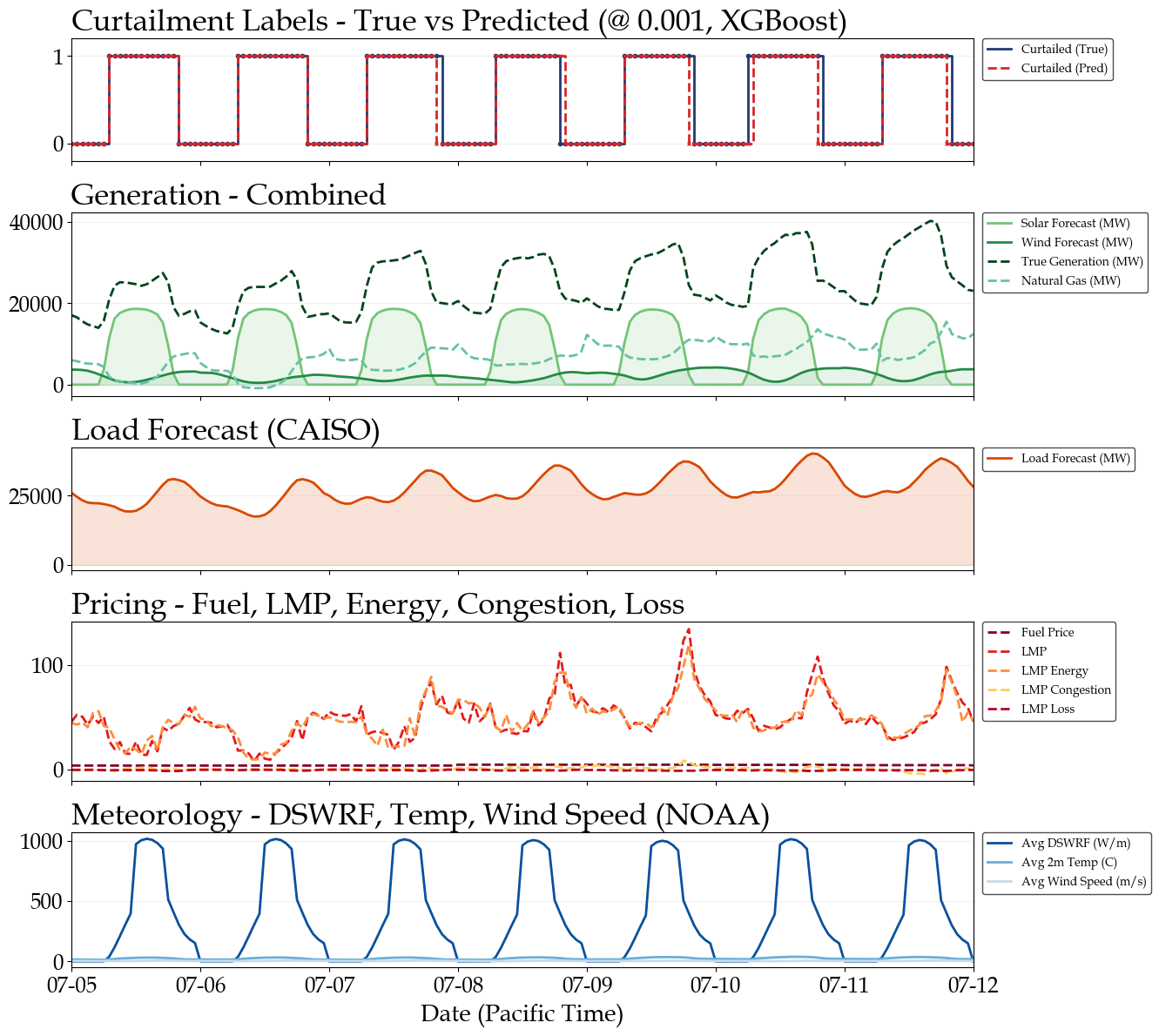}
    \caption{Example of XGBoost learning solar's influence on curtailment (07/05/2025 - 07/12/2025). Here, the correctly predicts curtailment  events during the day, when solar generation is the dominant determinant of curtailment.}
    \label{fig:performance}
\end{figure}

\begin{figure}[h!]
    \centering
    \includegraphics[width=1\linewidth]{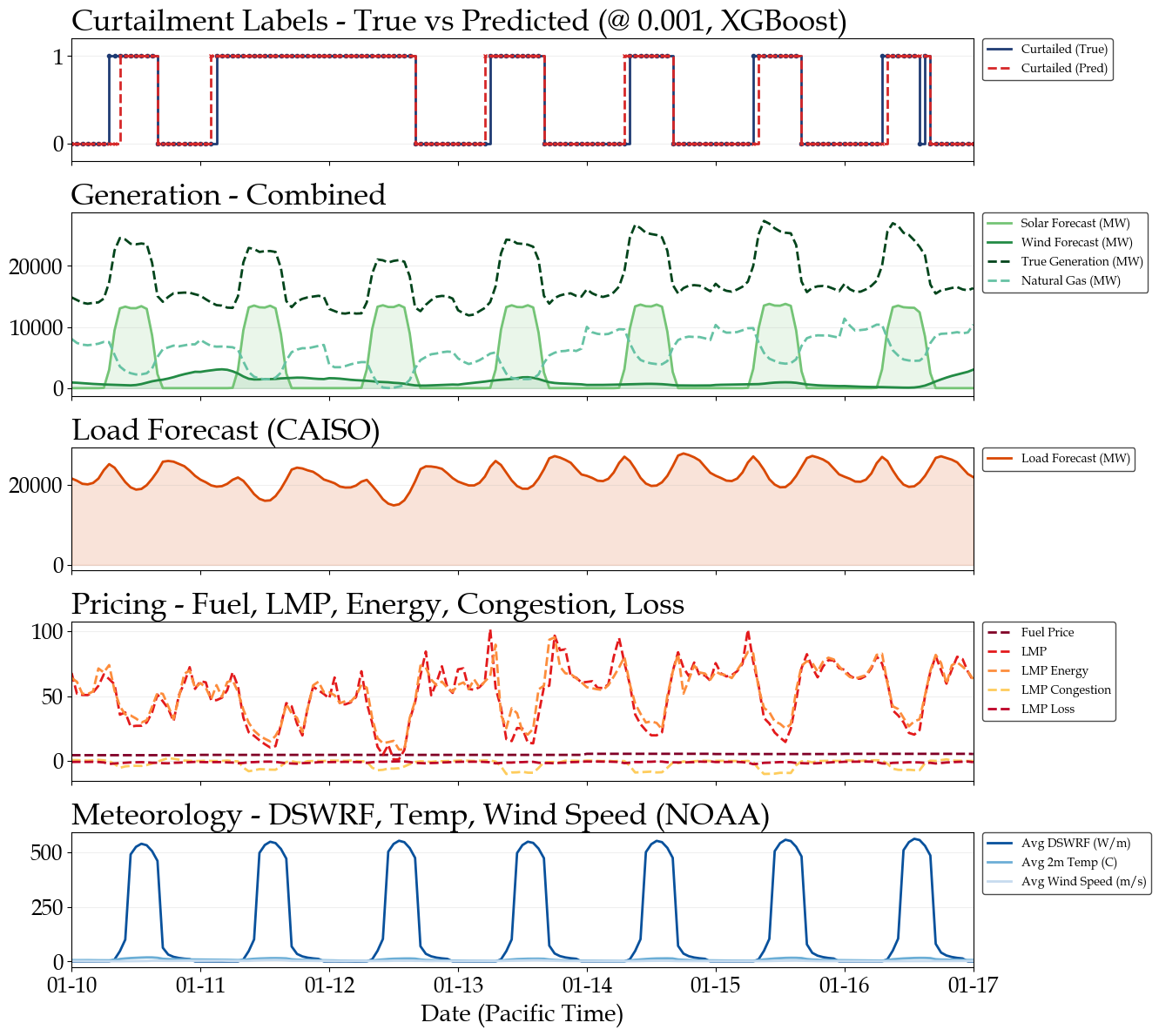}
    \caption{Example of XGBoost learning complex, nonlinear interactions for curtailment (1/10/2025 - 1/17/2025). Here, the model accurately predicts curtailment at night, even when the most intuitive driver (i.e., solar generation) is non-influential.}
    \label{fig:performance2}
\end{figure}

Figures \ref{fig:performance} and \ref{fig:performance2} show XGBoost's performance and the corresponding features over the course of two select weeks. Figure \ref{fig:performance} indicates that the XGBoost model leverages increases in solar-generation forecasts (and true generation) as leading indicators of curtailment. However, in Figure \ref{fig:performance2}, the model is still able to predict curtailment even at night, when solar production is near zero. If the model relied on a purely linear relationship, higher solar forecasts would increase curtailment risk in a uniform, context-independent way, and predictive power would be expected to degrade when solar output vanishes. Instead, this nighttime performance suggests the model may learn nonlinear interactions among features, where the influence of any single driver (e.g., solar) depends on the broader system state, such as combinations of low load, high wind, congestion, or price conditions, allowing curtailment to be detected under multiple operating regimes beyond simple one-feature trends.

\section{Conclusions \& Future Directions}
As renewable energy curtailment levels continue to increase in electric power systems worldwide, 
accurate operational forecasts of curtailment events will be highly useful to power producers and system operators alike. 
To this end, this study formulates and evaluates a multi-stage, rolling-horizon forecasting pipeline for day-ahead system-wide renewable curtailment-event prediction using publicly accessible grid, market, and weather information. 
Tested on one year of real-world data from CAISO, we find that ML-based classifiers, especially tree- and ensemble-based models, can considerably outperform deterministic baselines that rely on comparing system-wide generation and load. 

We position this work as a foundation for future research aimed at further improving curtailment forecasting. 
A natural extension of this work is to predict 
curtailment magnitude, duration, and spatial distribution (rather than a system-wide curtailment event trigger, as done in this work). 
Additionally, 
adjusting our models to align with the decision-maker's needs, who typically have asymmetric system costs to over- or under-predictions is an important area, and aligns with the increasing interest in value-oriented forecasting. 
Finally, while the year-long evaluation in this study is extensive, it does not establish generalizability to other electricity systems with different market structures, generation mixes, transmission and curtailment characteristics. Extending the framework to additional markets, where public curtailment and grid data are available, is an important future direction.

\ifCLASSOPTIONcaptionsoff
  \newpage
\fi


\bibliographystyle{IEEEtran}
\bibliography{references}

\end{document}